\documentclass{article}

\usepackage{arxiv}

\usepackage[T1]{fontenc}
\usepackage{graphicx,cite,amsmath,xcolor,amssymb,mathrsfs,adjustbox,multirow,esvect,hyperref,makecell,xfrac,subcaption,comment,mathbbol,enumitem,xurl}
\usepackage[textwidth=3cm,textsize=tiny]{todonotes}

\newcommand{\myparagraph}[1]{\noindent\textbf{#1}}

\title{Instance Reweighting for Adversarial Training\\
Helps Only Against the Training Attack}

\author{
  Giovanni Scodeller \\
  University of Genoa, Italy \\
  {\small ORCID: 0009-0003-2984-2949}
  \And
  Dario Lazzaro \\
  University of Genoa, Italy \\
  Sapienza University of Rome, Italy \\
  {\small ORCID: 0009-0007-5125-2290}
  \And
  Emanuele Ledda \\
  University of Cagliari, Italy \\
  {\small ORCID: 0000-0003-2856-9381}
  \AND
  Antonio Emanuele Cinà \\
  University of Genoa, Italy \\
  {\small ORCID: 0000-0003-3807-6417}
  \And
  Battista Biggio \\
  University of Cagliari, Italy \\
  {\small ORCID: 0000-0001-7752-509X}
  \And
  Giorgio Fumera \\
  University of Cagliari, Italy \\
  {\small ORCID: 0000-0001-5300-226X}
  \AND
  Davide Anguita \\
  University of Genoa, Italy \\
  {\small ORCID: 0000-0001-7523-5291}
  \And
  Fabio Roli \\
  University of Genoa, Italy \\
  University of Cagliari, Italy \\
  {\small ORCID: 0000-0003-4103-9190}
  \And
  Luca Oneto \\
  University of Genoa, Italy \\
  {\small ORCID: 0000-0002-8445-395X}
}

\begin{document}
\maketitle
\begin{abstract}

Adversarial training is one of the most effective defenses against adversarial examples, but it is computationally expensive due to the repeated generation of adversarial samples.
In practice, efficient yet suboptimal attacks (i.e., PGD) are used during training, motivating approaches that aim to improve AT without increasing its cost.
Among these, instance reweighting has gained significant attention.
Through a series of experiments across multiple architectures, datasets, and reweighting strategies, we show that: (i) existing instance reweighting methods are often compared under unfair or statistically unsound evaluation protocols, and (ii) their apparent robustness gains typically hold only against the specific attack used during training, failing to generalize to stronger evaluations (i.e., APGD and AutoAttack).
These findings indicate that instance reweighting may provide a misleading sense of robustness.
\end{abstract}


\section{Introduction}
\label{sec:intro}
Adversarial Examples (AEs) are inputs that have been subtly and deliberately perturbed with the goal of inducing Machine Learning (ML) models to produce incorrect predictions~\cite{biggio2013evasion,szegedy2013intriguing}. 
To counter this threat, numerous defense strategies have been proposed, including input transformation and purification~\cite{song2017pixeldefend}, model obfuscation or masking~\cite{liu2025gradient}, model regularization~\cite{dingeto2024comparative}, model verification~\cite{meng2022adversarial}, and adversarial example detection~\cite{villani2025detection}.

Among these approaches, Adversarial Training (AT) has emerged as one of the most effective and extensively studied methods for mitigating vulnerability to AE, consistently demonstrating strong empirical performance across diverse threat models and architectures~\cite{madry2017towards}.
This procedure is commonly formulated as a min-max optimization problem, in which an inner maximization step generates AE, while an outer minimization step updates the model parameters to classify these challenging inputs correctly.

However, the min-max nature of AT makes it computationally demanding, as it involves both model training and the generation of AEs~\cite{biggio2018wild,zhao2022adversarial,li2020towards,cina2025sigmazero}. 
Regarding the training process, given a fixed model architecture, state-of-the-art theoretical, software, and hardware solutions are already employed, since these strategies for training DNNs are already highly optimized for computational efficiency~\cite{bishop2023deep}.
In contrast, the generation of AE spans a broad spectrum of methods that vary significantly in both computational cost and attack effectiveness~\cite{cina2025attackbench}.
These methods range from simple, fast, but comparatively less effective methods (e.g., \texttt{FGSM}~\cite{goodfellow2014explaining}) to more sophisticated, computationally intensive, and highly effective techniques (e.g., \texttt{AutoAttack}~\cite{croce2020reliable} which is an ensemble of known attacks)~\cite{cina2025evaluating,cina2025attackbench}.
For this reason, practical implementations of AT typically rely on an attack procedure that balances effectiveness and computational tractability, with Projected Gradient Descent (\texttt{PGD})~\cite{madry2017towards} often serving as a widely adopted compromise.

The effectiveness of AT can be further enhanced through several complementary strategies. 
One approach involves designing or employing network architectures that are inherently more robust to adversarial perturbations~\cite{peng2023robust}. 
Another line of work focuses on enriching the training distribution by generating or leveraging synthetic data, enabling models to better capture adversarially relevant features~\cite{wang2023better}.
Although these techniques can yield substantial improvements, they often introduce considerable additional computational overhead~\cite{debenedetti2023scaling}, arising from increased model complexity, enlarged training datasets, or more intricate training pipelines.
Conversely, several strategies aim to reduce the computational cost of AT, such as selecting only a subset of AE during training~\cite{li2023less}, decreasing the number of adversarial example generations~\cite{zhang2020attacks}, or, as mentioned earlier, employing lighter attacks~\cite{wongfast}.
However, these approaches generally result in a marked reduction in AT effectiveness.

For this reason, researchers have proposed several methods to improve the effectiveness of AT without altering its computational requirements, e.g., by changing the AT loss~\cite{zhang2019theoretically} or via Instance Reweighting (IR)~\cite{zhang2020geometry, liu2021probabilistic,zhang2023memorization,sow2023doubly}.
In particular, IR has recently attracted considerable interest as it simply assigns different importance weights to AEs during training, typically giving higher weight during training to more effective (e.g., those with higher misprediction confidence) AEs~\cite{sow2023doubly}.
A key advantage of IR is that it does not modify the computational cost of AT, as it reweights the same AEs without introducing additional optimization steps or requiring the generation of extra AEs.
However, recent work suggests that the gains provided by reweighting may not consistently generalize to stronger evaluations involving attacks not used during training~\cite{fakorede2023vulnerability}.

In this work, we provide a comprehensive and systematic assessment of IR strategies within the context of AT. 
Our analysis highlights two central findings:
\begin{itemize}[noitemsep,topsep=0ex]
\item We show that widely adopted evaluation practices often overlook essential statistical considerations - most notably the use of an appropriate validation set for model selection - thereby leading to unreliable or misleading comparisons among reweighting methods;
\item We demonstrate that many IR strategies fail to generalize beyond the specific attacks used to generate AE during AT: while they may improve robustness against the particular attack employed during training (e.g., \texttt{PGD}), they often fail under stronger, more comprehensive adversarial evaluations (e.g., \texttt{AutoAttack}).
\end{itemize}
Taken together, these observations indicate that IR tends to overfit to the training-time attack used to generate AE, providing only narrow and fragile robustness, and thus a false sense of robustness that does not extend to more challenging adversarial scenarios.
\section{Preliminaries}
\label{sec:Preliminaries}
Given an input space $\mathcal{X}$ and a finite output space $\mathcal{Y}=\{1,\dots,k\}$, we consider a parametric model family $\mathcal{F}_\Theta$ induced by a parameter space $\Theta$. 
A common way to represent a multi-class predictor is through a vector-valued scoring function, formally defined as $\boldsymbol{f}_\theta:\mathcal{X}\rightarrow \hat{\mathcal{Y}} = \mathbb{R}^k$ where $\boldsymbol{f}_\theta(x)_y$ denotes the score assigned to class $y\in\mathcal{Y}$ (e.g., logits or unnormalized likelihoods).
A classifier~\cite{shalev2014understanding,bishop2023deep} is then obtained by coupling $\boldsymbol{f}_\theta$ with a decision rule, typically the argmax over class scores $\hat{y}=f_\theta(x)=\arg\max_{y\in\mathcal{Y}} \boldsymbol{f}_\theta(x)_y \in \hat{\mathcal{Y}} = \mathcal{Y}$.
Moreover, when probability estimates are required, the scores can be converted into a probability distribution over classes via the softmax function~\cite{bishop2023deep} $\mathbb{f}_\theta(x)=\mathrm{softmax} \left(\boldsymbol{f}_\theta(x)\right) \in \hat{\mathcal{Y}} = [0,1]^k$.

The quality of a classifier can be assessed via a loss function $\ell : \hat{\mathcal{Y}} \times \mathcal{Y} \rightarrow \mathbb{R}$, which quantifies the discrepancy between a predicted label $\hat{y}$ and the true label $y$.
In the context of classification, a commonly considered loss is the misclassification error, also referred to as the hard loss function, denoted by $\ell_H(\hat{y}, y)$.

A classifier is typically obtained by a learning algorithm $\mathscr{A}_{\mathcal{H}} : (\mathcal{X} \times \mathcal{Y})^{n} \rightarrow \mathcal{F}$, characterized by a set of hyperparameters $\mathcal{H}$.
Given a dataset of labeled examples $\mathcal{D} = \{ (x_i, y_i) \mid i \in \{1, \dots, n\} \}$, the algorithm searches for optimal parameters $\theta \in \Theta$ according to a prescribed learning criterion. The learning algorithm $\mathscr{A}_{\mathcal{H}}$ implicitly and/or explicitly induces both the functional form of the classifier $f_\theta$ and its parameterization $\theta$.  
Most learning algorithms can be formulated as the solution of the following optimization problem:
\begin{equation}
\label{eq:erm}
\textstyle
\min_{\theta} \ \sum_{i = 1}^n \ell_D \left(\boldsymbol{f}_{\theta}(x_i), y_i \right),
\end{equation}
that is, the goal is to find the parameters $\theta$ that minimize the empirical risk of $f_{\theta}$ over the dataset, using a differentiable surrogate loss $\ell_D$ that approximates the hard loss $\ell_H$.
\section{Adversarial Attacks}
\label{sec:Attacks}
In this work, we consider the classical indiscriminate white-box test-time bounded-perturbation evasion attack~\cite{biggio2018wild,cina2025attackbench}, hereafter referred to as the simple adversarial attack.
In this setting, the attacker has full knowledge of the classifier $f_\theta$ and is allowed to perturb the input $x$ within a prescribed attack budget $\delta \in \Delta$, resulting in the generation of an AE $\tilde{x} = x + \delta$ such that $y = f_\theta(x) \neq f_\theta(\tilde{x})$.
That is, the attacker aims to induce a misclassification by perturbing the sample $x$ so that the model’s prediction differs from the label originally assigned to $x$, regardless of which incorrect class is predicted.

In order to achieve this goal, the attacker has to solve the following optimization problem~\cite{chakraborty2021survey}:
\begin{equation}
\label{eq:optnp}
\textstyle
\max_{\delta \in \Delta}\ \ell_H\left(f_\theta(x+\delta), y\right).
\end{equation}
However, solving this problem poses several challenges.
First, defining the admissible perturbations set $\Delta$ for the attacker is non-trivial~\cite{carlini2017towards} and $\Delta$ can be, in general, non-convex.
Second, even if $\Delta$ is a convex set, Problem~\eqref{eq:optnp} is non-convex and non-differentiable due to the $\ell_H$ and the functional form of DNN-based classifiers.

To address these challenges, several relaxations are commonly adopted in practice.
Regarding the first issue, the perturbation set $\Delta$ is usually approximated by a norm-bounded set of the form $\Delta = \left\{ \delta \in \mathbb{R}^d : \lVert \delta \rVert_p \leq \varepsilon \right\}$, that is, the perturbation is constrained within an $\ell_p$ norm ball of $\varepsilon$-radius.
Under this formulation, $p$ is typically selected from $\{1, 2, \infty\}$~\cite{goodfellow2014explaining,liu2021probabilistic}, leading to a convex set, although more sophisticated perturbation sets can also be employed~\cite{carlini2017towards}.
For the second issue, the hard loss $\ell_H$ is commonly replaced by some differentiable surrogate loss $\ell_D$.
Based on these relaxations, Problem~\eqref{eq:optnp} can be reformulated as the following tractable optimization problem:
\begin{align}
\label{eq:optp}
\textstyle
\delta^*: \ \arg\max_{\lVert \delta \rVert_p \leq \varepsilon } \ \ell_D\left(\boldsymbol{f}_\theta(x+\delta), y\right),
\end{align}
where $\tilde{x}^* = x + \delta^*$ is the corresponding AE.
In order to solve Problem~\eqref{eq:optp}, one of the most widely adopted white-box approaches is the Projected Gradient Descent (\texttt{PGD}) attack~\cite{madry2017towards, croce2020reliable}, which iteratively updates the perturbation by performing a gradient ascent step on the surrogate loss followed by projection onto the feasible perturbation set.
Several variants of \texttt{PGD} have been proposed to mitigate its sensitivity to hyperparameter choices, such as the step size and the initialization of the perturbation; a notable example is Auto-PGD (\texttt{APGD})~\cite{croce2020reliable}, a parameter-free extension that automatically adapts the step size during optimization. 
Beyond PGD-based approaches, alternative attacks have been introduced, including the Fast Adaptive Boundary (\texttt{FAB}) attack~\cite{croce2020minimally}, which explicitly approximates the classifier’s decision boundary to compute minimal adversarial perturbations, and the \texttt{Square Attack}~\cite{andriushchenko2020square}, a score-based black-box method relying on randomized search rather than gradient information. 
Finally, methods that combine multiple complementary attacks have also been proposed, most notably \texttt{AutoAttack}~\cite{croce2020reliable}, an ensemble-based evaluation protocol that aggregates the strongest results from \texttt{APGD}, \texttt{FAB}, and \texttt{Square Attack} to provide a reliable and parameter-free benchmark for adversarial robustness evaluation.
\section{Adversarial Training}
\label{sec:AdversarialTraining}
AT extends the standard training by explicitly accounting for AEs.
Specifically, AT aims to learn model parameters that minimize the classification error over samples that can be adversarially manipulated within a prescribed perturbation set.
Formally, AT is defined as:
\begin{equation}
\label{eq:at}
\textstyle
\min_{\theta}\ 
\sum_{i = 1}^n
\max_{ \delta \in \Delta}
\ell_H \left(f_\theta(x_i+\delta), y_i\right).
\end{equation}
Problem~\eqref{eq:at} is typically solved via alternating minimization.
The outer minimization with respect to $\theta$ is handled using the methods developed for Problem~\eqref{eq:erm} using a particular $\ell^\theta_D$, while the inner maximization over the perturbations $\delta$ is addressed using the approaches introduced for Problem~\eqref{eq:optp} with another $\ell^\delta_D$.
In formal terms, Problem~\eqref{eq:at} takes the following form:
\begin{equation}
\label{eq:at2}
\textstyle
\min_{\theta} 
\sum_{i = 1}^n
\ell^\theta_D\left(\boldsymbol{f}_\theta(x_i + \delta_i^*), y_i\right),
\quad
\delta_i^* \in
\arg\max_{ \delta \in \Delta}
\ell^\delta_D\left(\boldsymbol{f}_\theta(x_i + \delta), y_i\right).
\end{equation}

In our setting, Vanilla AT (\texttt{VAT}) corresponds to Eq.~\eqref{eq:at2}, where both $\ell_D^{\theta}$ and $\ell_D^{\delta}$ are defined as the standard cross-entropy ($\mathrm{CE}$) loss.

\texttt{TRADES}~\cite{zhang2019theoretically}, for example, employs a composite loss for the optimization with respect to $\theta$, defined as:
\begin{align*}
\ell_D^{\theta}\left(\boldsymbol{f}_\theta(x + \delta), y\right) = \mathrm{CE}\left(\boldsymbol{f}_\theta(x+\delta), y\right) + \lambda \mathrm{KL} ( \mathbb{f}_\theta(x) | \mathbb{f}_\theta(x+\delta)),
\end{align*}
which combines the $\mathrm{CE}$ loss with a regularization term given by the Kullback-Leibler divergence between the model predictions on clean inputs and their adversarial counterparts balanced by $\lambda$.
For the inner optimization with respect to the $\delta$, \texttt{TRADES} uses $\ell_D^{\delta}\left(\boldsymbol{f}_\theta(x+\delta), y\right) = \mathrm{KL}( \mathbb{f}_\theta(x) | \mathbb{f}_\theta(x+\delta) )$, and typically solves the resulting maximization problem using \texttt{PGD}.

\texttt{MART}~\cite{wang2019improving} can be viewed as an extension of \texttt{TRADES}, where:
\begin{align*}
\ell_D^{\theta}\left(\boldsymbol{f}_\theta(x + \delta), y\right) = \mathrm{BCE}\left(\boldsymbol{f}_\theta(x+\delta), y\right) + \lambda (1-\mathbb{f}_{\theta}(x)_y) \mathrm{KL} ( \mathbb{f}_\theta(x) | \mathbb{f}_\theta(x+\delta)).
\end{align*}
The $\mathrm{CE}$ is replaced by a boosted cross-entropy ($\mathrm{BCE}$) and the Kullback-Leibler divergence term is reweighted. 
Instead, the classical $\mathrm{CE}$ is used in $\ell_D^{\delta}\left(\boldsymbol{f}_\theta(x+\delta), y\right) = \mathrm{CE}\left(\boldsymbol{f}_\theta(x+\delta), y\right)$.
\section{Instance Reweighting}
\label{sec:InstanceReweighting}
IR slightly modifies Problem~\eqref{eq:at2} by introducing a weight in front of each training sample~\cite{zhang2020geometry}.
Accordingly, it replaces the uniform average with a weighted objective:
\begin{equation}
\label{eq:ir}
\textstyle
\min_{\theta}\ 
\sum_{i = 1}^n w_i
\ell^\theta_D\left(\boldsymbol{f}_\theta(x_i + \delta_i^*), y_i\right),
\quad
\text{s.t.} \ \sum_{i = 1}^n w_i = 1,
\end{equation}
where different strategies have been proposed to set $w_i$ $i \in \{1, \cdots, n\}$.

\texttt{GAIRAT}~\cite{zhang2020geometry} assigns weights with higher importance to AEs that are closer to the model’s decision boundary.
To quantify this distance, it introduces the least PGD steps (LPS), defined as the minimum number of PGD iterations required to generate a successful AE.

\texttt{MAIL}~\cite{liu2021probabilistic} replaces the discrete and path-dependent LPS with a continuous, path-independent measure of attack strength, named probabilistic margin.
The latter is defined as the difference between the predicted probability of the true class and the highest probability assigned to any incorrect class after adversarial perturbation.

\texttt{VIR}~\cite{fakorede2023vulnerability} presents a new instance-wise reweighting approach that explicitly considers both the intrinsic vulnerability of individual training samples under AT and the loss of informative content caused by adversarial perturbations of clean inputs.

\texttt{GAIRAT}~\cite{zhang2020geometry}, \texttt{MAIL}~\cite{liu2021probabilistic}, and \texttt{VIR}~\cite{fakorede2023vulnerability} are state-of-the-art approaches that define $w_i$ in closed form.  
Other approaches, such as DONE~\cite{sow2023doubly} and MEOW~\cite{zhang2023memorization}, instead formulate a meta-optimization problem to learn the weights, which introduces additional optimization overhead and training complexity; therefore, they are not considered in this paper.
\section{Objectives and Experimental Setup}
\label{sec:ExperimentalSetup}

In this section, we first restate the objectives of this work and then describe the experimental setup designed to achieve them.
In particular, the goals of this study are twofold:
\begin{itemize}[noitemsep,topsep=0ex]
\item We aim to compare the considered methods under a unified and controlled evaluation framework, including standardized training procedures, AE generation protocols, hyperparameter selection strategies, and a strict separation between training, validation, and test sets. 
To ensure full reproducibility, we provide a publicly available implementation\footnote{\label{foo:git}\url{https://anonymous.4open.science/r/InstanceReweighting-6CE2}};
\item We investigate whether IR strategies generalize beyond the specific attack used during AT. 
In particular, AEs are generated using \texttt{PGD} during training, while robustness is evaluated using stronger attacks, including \texttt{AutoAttack}.
\end{itemize}
To achieve the above objectives, we adopt the following setup.

\vspace{.1cm}

\myparagraph{Architectures and datasets.}
We consider two architectures: \texttt{ResNet-18}~\cite{he2016deep} and \texttt{WideResNet-34-10}~\cite{zagoruyko2016wide}. 
All methods are evaluated on \texttt{CIFAR-10}~\cite{krizhevsky2009learning} and \texttt{SVHN}~\cite{netzer2011reading}. 
We use the predefined splits, reserve $10\%$ of the training set for validation, and restrict the test set to $3{,}000$ random samples for computational efficiency.

\vspace{.1cm}

\myparagraph{Training framework.}
We evaluate three AT baselines (\texttt{VAT}, \texttt{TRADES} and \texttt{MART}) and three IR methods (\texttt{GAIRAT}, \texttt{MAIL}, and \texttt{VIR}). 
All experiments are conducted within the original GAIRAT codebase\footnote{\url{https://github.com/zjfheart/Geometry-aware-Instance-reweighted-Adversarial-Training}}, which we adopt as a unified framework for data loading, preprocessing, and AE generation.
Each IR method is implemented according to its original formulation and hyperparameters setting if not specified otherwise~\cite{zhang2020geometry, liu2021probabilistic, fakorede2023vulnerability}, ensuring a consistent training pipeline.
All models are trained for $100$ epochs using mini-batch SGD with momentum $0.9$.
During training, AEs are generated with \texttt{PGD} ($K=10$ steps, step size $\alpha = 2/255$) under perturbation bound $\epsilon = 8/255$.
Moreover, whenever \texttt{TRADES} is involved in the training procedure, we follow its reference implementation released by Madry et al.\footnote{\url{https://github.com/yaodongyu/TRADES}}, where AEs are generated during training using \texttt{PGD} with Kullback-Leibler divergence.

\vspace{.1cm}

\myparagraph{Hyperparameter configurations.}
We evaluate all methods under two hyperparameter settings, denoted as \texttt{G-HYP} (reported in \texttt{GAIRAT}~\cite{zhang2020geometry}) and \texttt{M-HYP} (reported in \texttt{MAIL}~\cite{liu2021probabilistic}).
All experiments use a batch size of $128$. 
The IR methods are built upon the AT baselines: training initially follows the baseline objective, and the IR objective is introduced after the first learning rate decay.

For \texttt{CIFAR-10} under \texttt{G-HYP}, the weight decay depends only on the architecture:
$5 {\cdot} 10^{-4}$ for \texttt{ResNet-18} and $2 {\cdot} 10^{-4}$ for \texttt{WideResNet-34-10}.
The initial learning rate is $0.1$, decayed by a factor of $10$ at epochs $30$ and $60$.
Instead, for \texttt{WideResNet-34-10} with \texttt{TRADES}, the decay occurs at epochs $75$ and $90$.

For \texttt{MART}, following the configuration adopted in \texttt{GAIRAT}, we adopt the original configuration reported in~\cite{wang2019improving}. Specifically, for \texttt{ResNet-18} we use a learning rate of $0.01$ with weight decay $3.5 \cdot 10^{-3}$, while for \texttt{WideResNet-34-10} we use a learning rate of $0.1$ with weight decay $7 \cdot 10^{-3}$. In both cases, the learning rate is decayed by a factor of $10$ at epochs $75$ and $90$.

For \texttt{CIFAR-10} under \texttt{M-HYP}, \texttt{ResNet-18} uses weight decay $3.5 {\cdot} 10^{-3}$ and initial learning rate $0.01$, while \texttt{WideResNet-34-10} uses weight decay $7 {\cdot} 10^{-4}$ and initial learning rate $0.1$. In both cases, the learning rate is reduced by a factor of $10$ at epochs $75$ and $90$.

For \texttt{SVHN} with \texttt{ResNet-18}, both \texttt{G-HYP} and \texttt{M-HYP} follow the \texttt{CIFAR-10} configuration, except that \texttt{G-HYP} uses an initial learning rate of $0.01$.

As no official \texttt{WideResNet-34-10} configuration is provided for \texttt{SVHN}, both \texttt{G-HYP} and \texttt{M-HYP} follow the \texttt{CIFAR-10} configuration, with the initial learning rate set to $0.01$.

For the \texttt{MART-VIR} combination, since the original VIR paper~\cite{fakorede2023vulnerability} does not provide a specific hyperparameter configuration for \texttt{MART}, we adopt the \texttt{VIR} hyperparameter configuration used for \texttt{TRADES}, given the closer relationship between \texttt{MART} and \texttt{TRADES}.

\vspace{.1cm}

\myparagraph{Model selection.}
We select the checkpoint achieving the highest validation robust accuracy under \texttt{PGD-20} ($K=20$ steps) with $\epsilon = 8/255$ and $\alpha = 2/255$.

\vspace{.1cm}

\myparagraph{Test-time evaluation.}
Final results are reported in terms of accuracy in percentage on the original samples (\texttt{NAT}) and AEs generated using \texttt{PGD-100} ($K=100$ steps), \texttt{APGD}, and \texttt{AutoAttack} with the same $\epsilon = 8/255$ (and $\alpha = 2/255$ for \texttt{PGD-100}) of the in training and validation phases.
This allows to compute $\text{\texttt{Acc}}_\text{\texttt{NAT}}$, $\text{\texttt{Acc}}_\text{\texttt{PGD-100}}$, $\text{\texttt{Acc}}_\text{\texttt{APGD}}$ and $\text{\texttt{Acc}}_\text{\texttt{AutoAttack}}$.
\section{Experimental Results}
\label{sec:ExperimentalResults}
In this section, we report the experimental results obtained under the evaluation protocol described in Section~\ref{sec:ExperimentalSetup}.

\begin{figure}[t]
\centering
\includegraphics[width=.88\linewidth]{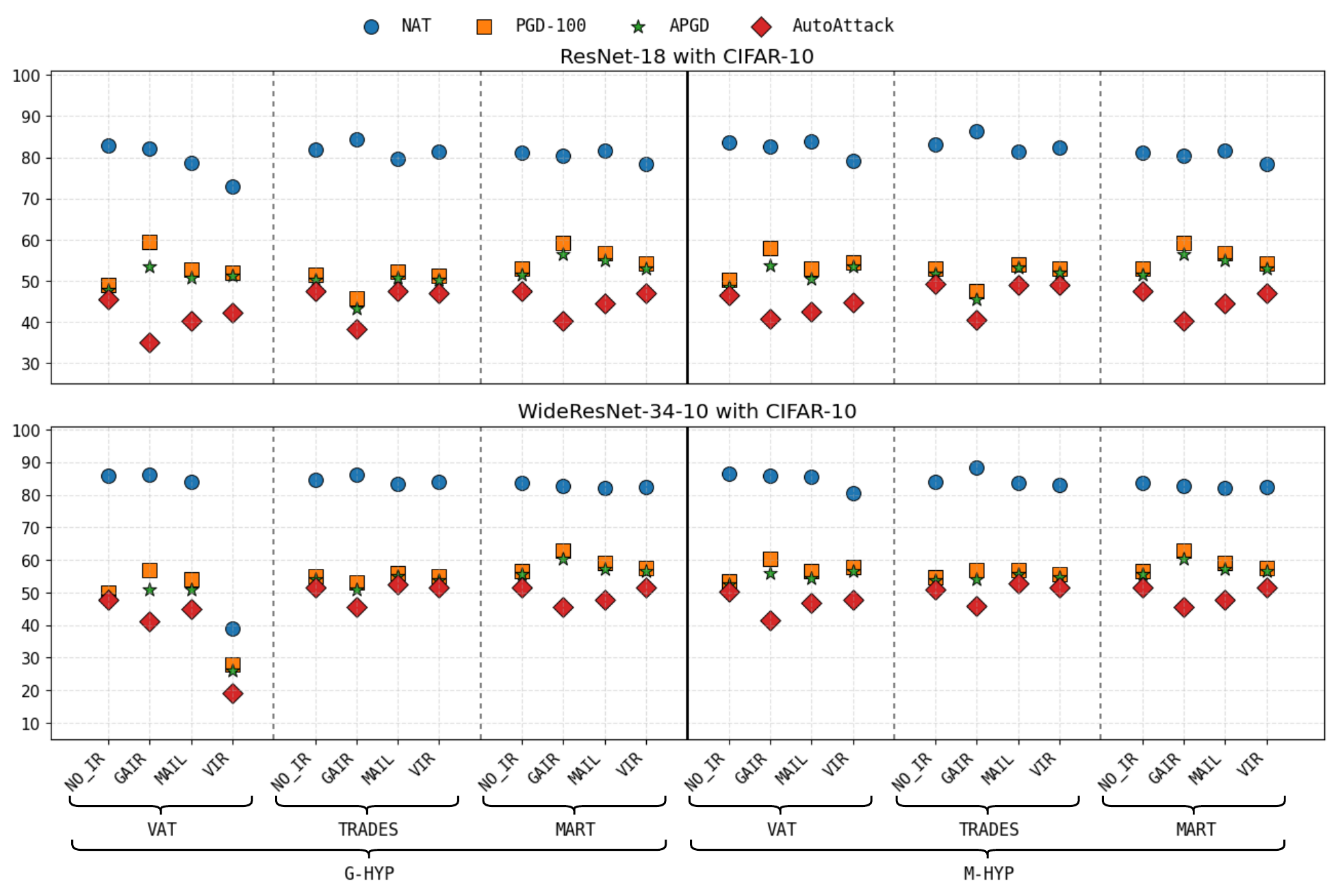}
\caption{\texttt{CIFAR-10}: Test accuracy for different architectures (\texttt{ResNet-18}, \texttt{WideResNet-34-10}).
The x-axis shows the combinations of AT strategies (\texttt{VAT}, \texttt{TRADES}, \texttt{MART}), either without IR (\texttt{NO\_IR}) or with IR methods (\texttt{GAIRAT}, \texttt{MAIL}, \texttt{VIR}), under different hyperparameter configurations (\texttt{G-HYP}, \texttt{M-HYP}).
The y-axis reports accuracy on natural samples (\texttt{NAT}) and AEs generated with \texttt{PGD-100}, \texttt{APGD}, and \texttt{AutoAttack}.}
\label{fig:exp:1}
\end{figure}

\begin{figure}[t]
\centering
\includegraphics[width=.88\linewidth]{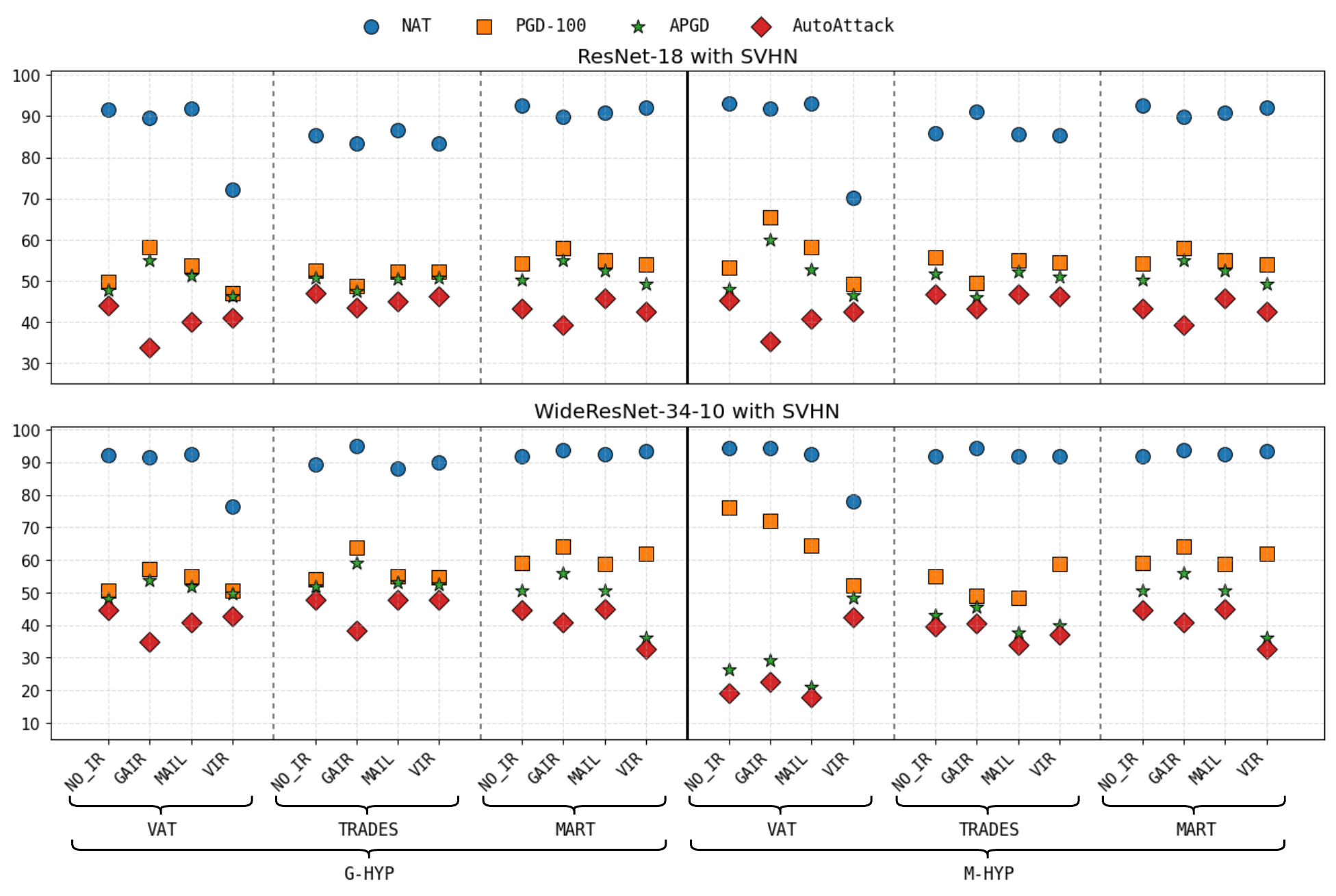}
\caption{\texttt{SVHN}: Test accuracy for different architectures (\texttt{ResNet-18}, \texttt{WideResNet-34-10}).
The x-axis shows the combinations of AT strategies (\texttt{VAT}, \texttt{TRADES}, \texttt{MART}), either without IR (\texttt{NO\_IR}) or with IR methods (\texttt{GAIRAT}, \texttt{MAIL}, \texttt{VIR}), under different hyperparameter configurations (\texttt{G-HYP}, \texttt{M-HYP}).
The y-axis reports accuracy on natural samples (\texttt{NAT}) and AEs generated with \texttt{PGD-100}, \texttt{APGD}, and \texttt{AutoAttack}.}
\label{fig:exp:2}
\end{figure}

Figures~\ref{fig:exp:1} and~\ref{fig:exp:2} summarize the results for different architectures (\texttt{ResNet-18} and \texttt{WideResNet-34-10}) and datasets (\texttt{CIFAR-10} and \texttt{SVHN}, respectively).
Each plot reports, on the x-axis, the combinations of AT strategies (\texttt{VAT}, \texttt{TRADES}, and \texttt{MART}), either without instance reweighting (\texttt{NO\_IR}) or combined with IR methods (\texttt{GAIRAT}, \texttt{MAIL}, and \texttt{VIR}), together with the considered hyperparameter configurations (\texttt{G-HYP} and \texttt{M-HYP}).
The y-axis shows the classification accuracy,in percentage, evaluated on the test set, both on original samples (\texttt{NAT}) and on AEs generated using \texttt{PGD-100}, \texttt{APGD}, and \texttt{AutoAttack}.

From Figure~\ref{fig:exp:1}, which reports the results on \texttt{CIFAR-10}, we can draw several observations.

Accuracy on original samples (\texttt{NAT}) appears consistent with the values reported in the original papers across both \texttt{ResNet-18} and \texttt{WideResNet-34-10}.
Robust accuracy under \texttt{PGD-100} is generally aligned with \texttt{APGD}, with \texttt{APGD} typically yielding slightly lower values, as expected from a stronger first-order attack.
Methods achieving the largest improvements under \texttt{PGD-100} often exhibit a significant drop in performance under stronger attacks (i.e., \texttt{AutoAttack}).
This behavior is particularly evident for \texttt{GAIRAT}, especially when combined with \texttt{VAT} and \texttt{MART}, across both architectures.
This trend is less pronounced for \texttt{TRADES}, where the gap between \texttt{PGD-100} and \texttt{AutoAttack} is generally smaller.
However, when combined with \texttt{GAIRAT}, \texttt{TRADES} tends to produce lower robustness under stronger attacks, while often achieving the highest clean accuracy.
For \texttt{MART}, IR methods consistently improve robustness under \texttt{PGD-100} compared to the \texttt{NO\_IR} baseline, but this improvement is typically accompanied by a degradation under \texttt{AutoAttack}.
Results for \texttt{MART} are identical across \texttt{G-HYP} and \texttt{M-HYP}, as the same hyperparameters are used.
When combining \texttt{VIR} with \texttt{MART} using hyperparameters originally designed for \texttt{TRADES}, we observe more stable behavior compared to other IR methods, although improvements over the baseline remain limited, and performance often stays close to the corresponding \texttt{NO\_IR} model.
The combination \texttt{VAT-VIR} under \texttt{G-HYP} shows significantly degraded performance, which is consistent with the fact that this configuration is not defined in the original works, highlighting the sensitivity of IR methods to the chosen hyperparameter setting.
Overall, IR methods show a strong dependency on the hyperparameter configuration, which can significantly affect both robustness and generalization, including the epoch at which reweighting is introduced (epoch $60$ in \texttt{G-HYP} vs epoch $75$ in \texttt{M-HYP}).
Across both architectures, \texttt{VIR} generally provides smaller gains compared to \texttt{GAIRAT} and \texttt{MAIL}, often yielding performance close to the corresponding \texttt{NO\_IR} baseline, especially under stronger attacks.

From Figure~\ref{fig:exp:2}, which reports the results on \texttt{SVHN}, we observe a similar behavior, with a few additional considerations.

Comparison with the original works is possible only for the case \texttt{ResNet-18}, as \texttt{WideResNet-34-10} is not evaluated on this dataset in prior work.
In the case of \texttt{ResNet-18}, clean accuracy is generally high (above $80\%$) across most methods, with \texttt{M-HYP} often yielding slightly better results. \texttt{TRADES}-based models tend to achieve lower clean accuracy compared to \texttt{VAT} and \texttt{MART}.
The combination \texttt{VAT-VIR} consistently results in lower clean accuracy, indicating higher sensitivity to the training configuration.
Under stronger attacks (i.e., \texttt{AutoAttack}), \texttt{VIR} tends to degrade less than other IR methods, often achieving better performance than \texttt{GAIRAT} and \texttt{MAIL}, despite weaker results under \texttt{PGD-100}.
Differences between \texttt{G-HYP} and \texttt{M-HYP} are generally limited for \texttt{ResNet-18}.
However, for \texttt{VAT}, \texttt{M-HYP} consistently improves robustness under \texttt{PGD-100}, particularly when combined with \texttt{GAIRAT} and \texttt{MAIL}, with limited but consistent transfer to stronger attacks.
One possible explanation is that introducing IR at a later stage of training (epoch $75$ in \texttt{M-HYP}) may reduce over-specialization to the training-time attack.
Models trained with \texttt{TRADES} generally exhibit lower performance under \texttt{PGD-100}, but achieve more stable results under stronger attacks, suggesting a lower degree of over-specialization to the training-time attack.
For \texttt{WideResNet-34-10}, the most significant differences between \texttt{G-HYP} and \texttt{M-HYP} are observed for \texttt{VAT}-based methods.
In particular, \texttt{M-HYP} tends to achieve higher robustness under \texttt{PGD-100}, but at the cost of reduced generalization to stronger attacks.
This behavior suggests a stronger over-specialization to the training-time attack.
A possible explanation is that \texttt{G-HYP}, which reduces the learning rate at an earlier stage of training, may help mitigate overfitting, whereas the later introduction of IR in \texttt{M-HYP} (epoch $75$ vs $60$) can lead to a more pronounced over-specialization effect.
Interestingly, this behavior appears to be partially mitigated when using \texttt{VIR} with \texttt{VAT} under \texttt{M-HYP}.
Additional differences between \texttt{G-HYP} and \texttt{M-HYP} are observed for \texttt{TRADES}-based methods, with \texttt{G-HYP} generally yielding better performance across both weak and strong attacks.

Overall, the results across both \texttt{CIFAR-10} and \texttt{SVHN} reveal consistent trends.
IR methods consistently improve robustness against attacks similar to those used during training (i.e., \texttt{PGD}), often by a significant margin.
However, these improvements rarely transfer to stronger evaluations (i.e., \texttt{AutoAttack}), where IR methods typically match or underperform the corresponding \texttt{NO\_IR} baseline.
In several cases, the methods achieving the largest gains under \texttt{PGD-100} also exhibit the largest degradation under \texttt{AutoAttack}, suggesting a form of over-specialization to the training-time attack rather than a genuine improvement in adversarial robustness.
Conversely, \texttt{TRADES}-based models tend to provide more stable performance across different attacks, trading off some robustness under \texttt{PGD-100} for improved generalization to stronger evaluations.
Finally, in some cases, the baselines obtained in our experiments achieve higher robustness than those reported in the original works (e.g., for \texttt{MAIL} on \texttt{ResNet-18}).
As a result, the relative gains of IR methods may appear smaller in our setting.
This discrepancy is likely due to differences in the experimental protocol, including hyperparameter configurations and the use of validation/test splits, which were not handled in the same way in the original works.
\section{Conclusions}
\label{sec:Conclusions}
In this work, we provided a controlled and unified evaluation of IR strategies within AT.
By standardizing architectures, hyperparameters, model selection, and evaluation protocols, we enabled a fair comparison between IR methods and strong AT baselines.

Our results highlight two main findings.
First, commonly adopted experimental practices, particularly the lack of proper validation-based model selection, can lead to unreliable or inflated robustness claims.
When consistent and statistically sound procedures are enforced, the advantages of several IR methods substantially diminish.

Second, IR often improves robustness only against the specific attack used during training.
While gains are observed against \texttt{PGD}-based evaluations, they frequently disappear under stronger and more comprehensive attacks such as \texttt{AutoAttack}.
This indicates that IR tends to overfit to the training-time attack, providing narrow and fragile robustness rather than genuine generalization within the threat model.

Overall, although computationally appealing, IR does not consistently deliver robust improvements and may create a false sense of security.
Our findings stress the importance of rigorous evaluation protocols and attack-agnostic robustness assessment when claiming progress in adversarial defense.
%
\subsubsection{Acknowledgment} This work is partially supported by
(i) project ELSA (European Lighthouse on Secure and Safe AI) funded by the European Union's Horizon Europe under the grant agreement No.~101070617,
(ii) project SERICS (PE00000014) and FAIR (PE00000013) under the NRRP MUR program funded by the EU - NGEU, and
(iii) project FISA-2023-00128 funded by the MUR program ``Fondo italiano per le scienze applicate''.
Lastly, this work was carried out while Dario Lazzaro was enrolled in the Italian National Doctorate on Artificial Intelligence run by the Sapienza University of Rome in collaboration with the University of Genoa, funded by ``Unione europea-Next Generation EU,  Missione 4 Componente 1 CUP B53C23003580004''.

\bibliographystyle{unsrt}  
\bibliography{biblio_IRW}

\end{document}